\def\withsupplement{1}
\documentclass[letterpaper]{article} 
\usepackage{aaai2027}  
\usepackage[hyphens]{url}  
\usepackage{graphicx} 
\def\UrlFont{\rm}  
\usepackage{natbib}  
\usepackage{caption} 
\usepackage{algorithm}
\usepackage{algorithmic}

\usepackage{newfloat}
\usepackage{listings}
\DeclareCaptionStyle{ruled}{labelfont=normalfont,labelsep=colon,strut=off} 
\floatstyle{ruled}
\newfloat{listing}{tb}{lst}{}
\floatname{listing}{Listing}

\usepackage{booktabs}
\usepackage{multirow}
\usepackage{amsmath}
\usepackage{subcaption}
\usepackage{enumitem}
\title{Schema-Mem: Structured and Evolving Memory for\\ Long-term Conversational Knowledge}
\author {
    Jiajun Zhu\textsuperscript{\rm 1},
    Kai Zhang\textsuperscript{\rm 1}\corresponding,
    Yalong He\textsuperscript{\rm 2},
    Meikai Bao\textsuperscript{\rm 1},
    Ye Liu\textsuperscript{\rm 1},
    Renyu Zhu\textsuperscript{\rm 3},
    Runze Wu\textsuperscript{\rm 4}
}
\affiliations {
    \textsuperscript{\rm 1}State Key Laboratory of Cognitive Intelligence, University of Science and Technology of China\\
    \textsuperscript{\rm 2}University of Electronic Science and Technology of China, Chengdu, China\\
    \textsuperscript{\rm 3}NetEase, Inc., Hangzhou, China\\
    \textsuperscript{\rm 4}IROOTECH TECHNOLOGY, Hangzhou, China\\
    \{jiajunzhu, baomeikai\}@mail.ustc.edu.cn, kkzhang08@ustc.edu.cn, 2023120905014@std.uestc.edu.cn, yeliu.liuyeah@gmail.com, \{zhurenyu, wurunze1\}@corp.netease.com
}

\begin{document}

\maketitle

\begin{abstract}
Long-term conversational agents require memory systems that continuously acquire and maintain user-specific knowledge from unstructured dialogue histories. Existing LLM memory solutions often rely on flat text storage or coarse summaries, which suffer from redundancy and weak factual grounding, making it difficult to reason over evolving information in long-term interactions. To address this issue, we propose \textit{Schema-Mem}, a structured and evolving memory framework inspired by Schema Theory in cognitive psychology, which represents conversational knowledge as fact-level schema units. Schema-Mem incrementally builds a connected memory graph by extracting key facts from each dialogue turn, linking related historical units through hybrid lexical-semantic search, and refining memory via LLM-based verification to resolve conflicts and incorporate new details. For response generation, it performs multi-source retrieval to provide grounded evidence for reliable answers. Extensive experiments on LoCoMo and LongMemEval show the efficacy of Schema-Mem in maintaining long-term memory and producing reliable responses during extended interactions.
\end{abstract}

\begin{links}
    \link{Code}{https://github.com/JiajunZhu530/Schema-Mem}
    \link{Extended version}{https://arxiv.org/abs/2612.03541}
\end{links}

\section{Introduction}
Large Language Models (LLMs) have become a strong foundation for conversational agents~\cite{matarazzo2025survey, yi2025survey}, but they still struggle with long dialogue histories due to limited context windows and lost-in-the-middle effects~\cite{baek-etal-2025-revisiting}. As conversations grow longer, important information from earlier interactions becomes increasingly difficult to preserve and reuse, leading to degraded long-term reasoning and response consistency. Without explicit memory mechanisms, these limitations become even more pronounced~\cite{jia2025evaluating}.

To better support long-term interactions, recent research has augmented LLM-based conversational agents with \textbf{explicit memory mechanisms}~\cite{hips}. Early memory systems represent dialogue histories as discrete retrievable text chunks at different levels of granularity (e.g., utterance, turn, or session level)~\cite{pan2025memory, tan2025prospect}, but often fail to capture semantic and relational dependencies within context of the conversation. More recent approaches represent and organize long-term conversational memory using explicit structures, such as trees, graphs, or hierarchical abstractions, to better preserve relationships and support long-term reasoning~\cite{yue2026hypermem, wu2025sgmem, Zhang2026HiMemHL, gutierrez2025rag, xu2025memory}.

\begin{figure}[t]    
\centering        
\includegraphics[width=0.95\columnwidth]{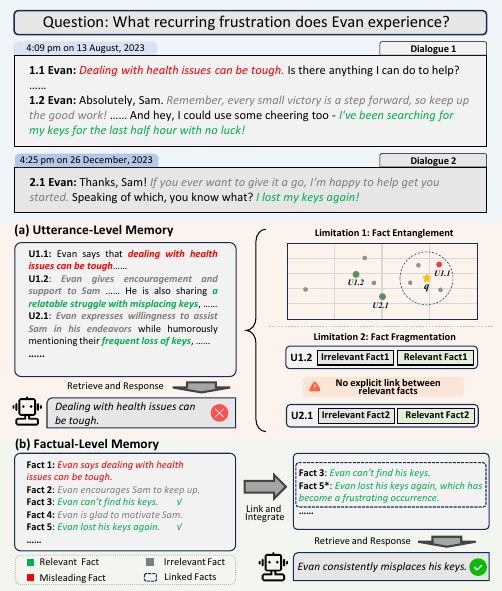}    
\caption{Comparison of memory at different levels. The Fact Entanglement grid depicts a schematic semantic space: dots and star $q$ denote utterance and query embeddings, and the dashed circle marks the retrieval neighborhood.}
\label{fig:intro}
\end{figure}

Despite these advances, existing memory representations still struggle to support reliable factual reasoning and long-term memory maintenance. Although recent methods introduce increasingly sophisticated memory structures, their underlying memory units are still typically constructed at the utterance level through coarse segmentation or summarization, leaving individual facts implicit rather than explicitly represented. As illustrated in Figure~\ref{fig:intro}(a), this utterance-level design suffers from two key limitations: \textbf{fact entanglement}, where facts stored in the same memory unit semantically interfere with one another, making relevant facts harder to retrieve, and \textbf{fact fragmentation}, where related facts are scattered across different utterances without explicit connections. Consequently, useful evidence can be both diluted and disconnected during memory access. For example, utterances 1.2 and 2.1 contain clues that Evan repeatedly loses his keys, but these clues are entangled with unrelated supportive content, while across 1.2 and 2.1 the related clues remain fragmented and cannot be naturally combined into a coherent recurring fact. As a result, the memory system fails to surface this evidence effectively and instead relies on the misleading statement ``dealing with health issues can be tough,'' which leads to an incorrect answer. In contrast, Figure~\ref{fig:intro}(b) shows that factual-level memory provides a finer-grained representation, making relevant facts easier to retrieve precisely and to further link and integrate effectively, thus better supporting accurate response generation.

To address these challenges, we propose \textbf{Schema-Mem}, a structured memory framework that stores and evolves conversational knowledge at the factual level.
Inspired by Schema Theory in cognitive psychology~\cite{anderson1984schema}, which posits that human knowledge is organized into structured schemas incrementally refined as new information arrives, Schema-Mem represents salient facts as schema units and links them to related historical units, forming a structured knowledge scaffold for cross-turn aggregation and continual refinement. Specifically, Schema-Mem first extracts key information from conversation histories into schema units that capture factual content and salient elements. It then identifies candidate-related units via a hybrid retrieval strategy combining lexical matching with semantic similarity, and uses an LLM to validate relational relevance and establish reliable links. Schema-Mem further consolidates new units with these candidates to enrich missing details and resolve potential conflicts, allowing memory to evolve with the conversation rather than naively accumulate. At inference time, Schema-Mem retrieves query-relevant schema units together with their linked context, grounding the LLM with both structured facts and supporting dialogue evidence to improve retrieval precision and response consistency.

In summary, the main contributions of our work can be summarized as follows:

\begin{itemize}[leftmargin=0.5cm] 
    \item We identify two fundamental limitations of widely used utterance-level memory representations and introduce factual-level memory as a new perspective for long-term conversational memory.
    \item We propose Schema-Mem, a structured and evolving memory framework that represents conversational knowledge as interconnected factual schema units, enabling continual schema linking and updating to aggregate related facts and maintain memory consistency over time.
    \item We conduct extensive evaluations of Schema-Mem on LoCoMo and LongMemEval, demonstrating that it consistently outperforms strong baselines in long-context conversational settings.  
\end{itemize}

\section{Related Work}

\paragraph{Memory Systems for LLM-based Agents.}

LLMs face significant challenges with long-context information in extended dialogs \cite{liu2025comprehensive, li2024long}, due to context window limits and degraded comprehension near the upper bound \cite{baek-etal-2025-revisiting}. Recent work augments LLMs with external memory modules  \cite{hu2025memory}: MemGPT \cite{packer2023memgpt} introduces virtual context management that transfers information between LLMs and external storage; MemoryBank \cite{zhong2024memorybank} draws on human memory decay and reinforcement to update and selectively forget information; A-Mem \cite{xu2025mem} adopts structured memory evolution with interconnected units to capture changes in long-term dialogues. However, these approaches typically treat memory as unstructured text \cite{Zeng2024OnTS}, where coarse granularity hinders precise retrieval and updating of fine-grained facts \cite{Zhang2024ASO, Du2025MemR3MR}, and new information is appended rather than integrated \cite{xu2025mem, Zhang2024ASO}. In contrast, Schema-Mem structures memory at the proposition level, organizing facts into schema units and explicitly linking related units across dialogues, enabling precise retrieval, incremental integration, and coherent long-term representation.

\paragraph{Structured Knowledge Extraction and Applications.}

Extracting structured knowledge from unstructured text is a fundamental NLP problem \cite{dagdelen2024structured, wu-etal-2024-learning, mo2025kggen}, traditionally studied through tasks such as named entity recognition, relation extraction, and event extraction \cite{9039685, nguyen2015relation, xiang2019survey}. Recent approaches construct and integrate richer knowledge structures for downstream tasks, retrieval, and reasoning, including knowledge-graph-enhanced classification \cite{liu2023enhancing}, graph-based retrieval \cite{guo2024lightrag}, structured reasoning and verification \cite{bao2026learn, liu2025detect}, temporal knowledge graphs \cite{rasmussen2025zep}, and dynamically composable memory graphs \cite{ke-etal-2025-flexibly}. However, these methods mainly rely on static or one-shot construction with limited support for continuous memory evolution between conversations. In contrast, Schema-Mem treats factual-level schema units as persistent memory elements that are dynamically linked and consolidated over time, enabling evolving structured memory for long-term conversational question answering.

\begin{figure*}[ht]
    \centering
    \includegraphics[width=0.86\textwidth]{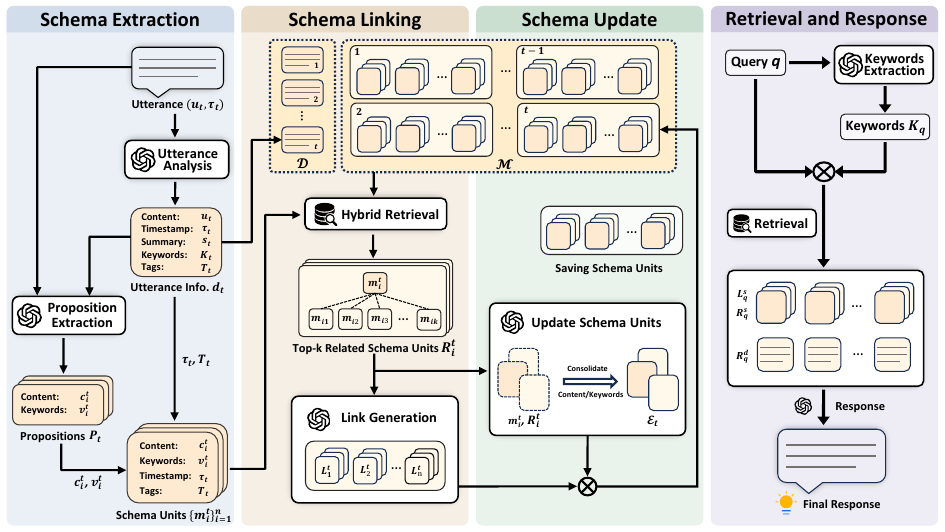}
    \caption{The framework of our Schema-Mem. It consists of four modules: (1) Schema Extraction, (2) Schema Linking, (3) Schema Update, and (4) Schema Retrieval and Response Generation.}
    \label{fig:framework}
\end{figure*}

\section{Methodology}
We propose Schema-Mem for implementing long-term conversational memory, aiming to generate consistent responses by storing and utilizing information spanning the conversation history. Given a historical conversation $U = \{(u_1,\tau_1), (u_2,\tau_2), \ldots, (u_t,\tau_t)\}$, where \(u_t\) is the content of the utterance and \(\tau_t\) its associated timestamp at turn \(t\), the framework aims to retain the conversational history and generate responses to a query \(q\) that are consistent with the context of \(U\). As shown in Figure~\ref{fig:framework}, Schema-Mem comprises four main modules: (1) \textbf{Schema Extraction}, which extracts raw dialogue into predicate-argument structures and metadata; (2) \textbf{Schema Linking}, which establishes semantic connections between newly generated schema units and historical units through hybrid retrieval and LLM-based verification; (3) \textbf{Schema Update}, which dynamically integrates new schema units with historical context to ensure memory consistency and evolution; and (4) \textbf{Schema Retrieval and Response Generation}, which synthesizes evidence to generate accurate responses.

\subsection{Schema Extraction}

Schema Extraction aims to identify key facts from raw conversations and transform them into a structured memory representation that is suitable for storage, retrieval, and evolving. Specifically, Schema-Mem first leverages an LLM to analyze each utterance and extract key semantic information. To preserve contextual coherence across turns, the summary from the previous turn of the utterance $s_{t-1}$ is concatenated with the current content of the utterance $u_t$ and the timestamp $\tau_t$ and fed into the LLM:
\begin{equation}
(s_t, K_t, T_t) = \mathrm{LLM}(s_{t-1}, u_t, \tau_t),
\tag{1}
\end{equation}
where $s_t$, $K_t$, and $T_t$ denote the summary, keywords, and categorical tags of the current turn, respectively. Tags provide higher-level semantic categories that support coarse topical organization and memory filtering. $u_t$, $\tau_t$, $s_t$, $K_t$ and $T_t$ together compose the utterance information, which is defined as $d_t = \langle u_t, \tau_t, s_t, K_t, T_t \rangle$. $d_t$ is stored in the utterance repository $\mathcal{D}$ for response generation. After obtaining the utterance-level information, Schema-Mem further extracts factual information from the conversation. We refer to such factual information as propositions, which are represented as $p_i^t = \langle c_i^t, v_i^t \rangle$, where $c_i^t$ denotes the content of the proposition, and $v_i^t$ denotes the set of proposition keywords, which explicitly includes the predicate and arguments of the proposition. Concretely, for the current turn, we prompt the LLM to extract factual knowledge and output it in the form of a proposition set:
\begin{equation}
\mathcal{P}_t = \mathrm{LLM}(u_t, \tau_t, u_{t-3:t-1}, \tau_{t-3:t-1}, K_t),
\tag{2}
\end{equation}
where $\mathcal{P}_t = \{p_1^t, p_2^t, \dots, p_n^t\}$ is the set of propositions extracted from the current utterance. To ensure completeness of the factual extraction, we additionally provide the preceding three turns $u_{t-3:t-1}$ as a contextual input to the LLM.

Finally, the proposition content, proposition keywords, timestamp and the tags of the associated utterance are combined to form a schema unit. The $i$-th schema unit extracted from $u_t$ is defined as:
\begin{equation}
m_i^t = \langle c_i^t, v_i^t, \tau_t, T_t \rangle.
\tag{3}
\end{equation}
Schema units serve as the minimal structured storage elements in Schema-Mem. After processing the schema units $\{m_i^t\}_{i=1}^{n}$ with Schema Linking and Schema Update, they can be stored in the schema repository $\mathcal{M}$.

\subsection{Schema Linking}

Schema Linking establishes explicit connections between newly generated schema units and historical schema units, organizing related facts across dialogue turns into a traceable memory structure. To robustly identify cross-turn relevance under paraphrasing and lexical variation, Schema-Mem adopts a hybrid retrieval strategy that combines lexical matching and semantic similarity, followed by an LLM-based refinement step.

Specifically, let $\mathcal{M}_{<t}$ denote the set of historical schema units stored before turn $t$. For each current schema unit $m_i^t$ and historical unit $m_j \in \mathcal{M}_{<t}$, we compute a fused relevance score combining semantic similarity and BM25:
\begin{equation}
\begin{aligned}
\mathrm{Score}(m_i^t, m_j)
&= \alpha \cdot \mathrm{Sim}(m_i^t, m_j) \\
&\hfill + (1-\alpha)\cdot \mathrm{BM25}(m_i^t, m_j),
\end{aligned}
\tag{4}
\end{equation}
where $\mathrm{Sim}(\cdot)$ denotes semantic similarity (cosine similarity) and $\mathrm{BM25}(\cdot)$ measures lexical overlap, both normalized over the candidate pool per query before linear fusion with weight $\alpha \in [0,1]$. Based on this score, we retrieve the Top-$k$ related historical units:
\begin{equation}
R_i^t = \mathrm{TopK}_{m_j \in \mathcal{M}_{<t}} \ \mathrm{Score}(m_i^t, m_j),
\tag{5}
\end{equation}
where $R_i^t=\{m_{i1}, m_{i2}, \dots, m_{ik}\}$, and $m_{ir}$ ($1 \le r \le k$) denotes the $r$-th highest-scoring historical schema unit retrieved for $m_i^t$.

To improve efficiency, instead of invoking the LLM independently for each schema unit, we batch all schema units extracted at the current turn together with their retrieved candidates and perform joint filtering in a single call. Let $\{m_i^t\}_{i=1}^{n}$ denote the collection of schema units generated in turn $t$, and $\{R_i^t\}_{i=1}^{n}$ denote their Top-$k$ related schema units. The LLM outputs the final linked set for each schema unit:
\begin{equation}
\{L_i^t\}_{i=1}^{n} = \mathrm{LLM}\big(\{m_i^t\}_{i=1}^{n}, \{R_i^t\}_{i=1}^{n}\big),
\tag{6}
\end{equation}
where $L_i^t \subseteq R_i^t$. The resulting links between $m_i^t$ and elements in $L_i^t$ are used to support subsequent memory retrieval and response generation.

\subsection{Schema Update}

Schema Update aims to fuse and refine the schema units generated at the current turn by integrating relevant information from historical memory. Because conversational facts may evolve across turns, directly appending new units can accumulate redundant or conflicting fragments. Schema-Mem therefore consolidates each current schema unit with its Top-$k$ retrieved historical candidates, updating factual content and keywords to form a more coherent memory representation.

To improve efficiency, Schema-Mem performs schema updating in a batched manner over the current units $\{m_i^t\}_{i=1}^{n}$ and their full Top-$k$ retrieved candidate sets $\{R_i^t\}_{i=1}^{n}$, rather than restricting updates to linked units. The LLM checks relevance and consistency across these candidates and selectively refines only the units requiring consolidation, including unlinked historical ones:
\begin{equation}
\mathcal{E}_t
= \mathrm{LLM}\bigl(\{m_i^t\}_{i=1}^n,\ \{R_i^t\}_{i=1}^n\bigr),
\tag{7}
\end{equation}
where $\mathcal{E}_t$ denotes the set of all schema units updated at turn $t$, including both current schema units and historical candidate units refined during consolidation. This batched update strategy improves efficiency and promotes memory consistency, and the updated units are stored for subsequent retrieval and response generation.

\subsection{Schema Retrieval and Response Generation}

Given the user's query, Schema-Mem retrieves the most relevant evidence from the structured memory repository. Specifically, given a query \(q\), we first decompose the query into a set of keywords \(K_q\) using LLMs, explicitly capturing the entities, relations, and constraints of the query:
\begin{equation}
K_q = \mathrm{LLM}(q).
\tag{8}
\end{equation}
Subsequently, Schema-Mem employs a hybrid retrieval strategy within the schema unit memory repository, combining BM25 and semantic similarity to retrieve the Top-\(k\) schema units most relevant to the query, denoted as:

\begin{equation}
\begin{aligned}
R_q^{s}
&= \mathrm{TopK}_{m_j \in \mathcal{M}} \Big(
 \alpha\cdot \mathrm{Sim}(q, m_j) \\
&\quad + (1-\alpha)\cdot \mathrm{BM25}(K_q, m_j)
\Big),
\end{aligned}
\tag{9}
\end{equation}
where $m_j \in \mathcal{M}$ represents a schema unit in the schema repository $\mathcal{M}$, and both scores are normalized over $\mathcal{M}$ for query $q$ before fusion. At the same time, the linked schema units of $R_q^{s}$, denoted as $L_q^{s}$, are also extracted from $\mathcal{M}$. To compensate for any potential missing contextual details in the structured representation, Schema-Mem also performs semantic retrieval directly from the original dialogue history, retrieving the Top-\(k\) most semantically similar utterance segments to the query, denoted as:
\begin{equation}
R_q^{d} = \mathrm{TopK}_{d \in \mathcal{D}}\big(\mathrm{Sim}(q, d)\big),
\tag{10}
\end{equation}
where \(d\) denotes an utterance entry in the utterance repository \(\mathcal{D}\). Finally, Schema-Mem combines the retrieved schema units, their linked units, and the retrieved utterance segments as evidence, and feeds them to the LLM together with the query \(q\) to generate the final response.

\begin{table*}[t]
  \centering
  \caption{Main results on the LoCoMo benchmark across multi-hop, temporal, open-domain, and single-hop. Best and second-best results are highlighted in \textbf{bold} and \underline{underlined}, respectively.}
  \label{tab:locomo_results}

  \renewcommand{\arraystretch}{1}
  \setlength{\tabcolsep}{4pt} 


    \begin{tabular}{l|l|cc|cc|cc|cc|cc}
      \toprule
      \multirow{3}{*}{\textbf{Model}} 
      & \multirow{3}{*}{\textbf{Method}} 
      & \multicolumn{8}{c|}{\textbf{Category}} 
      & \multicolumn{2}{c}{\textbf{Avg. Rank}} \\
      \cmidrule(lr){3-10}\cmidrule(lr){11-12}
      & 
      & \multicolumn{2}{c|}{\textbf{Multi Hop}} 
      & \multicolumn{2}{c|}{\textbf{Temporal}} 
      & \multicolumn{2}{c|}{\textbf{Open Domain}} 
      & \multicolumn{2}{c|}{\textbf{Single Hop}} 
      & \multirow{2}{*}{\textbf{F1}} 
      & \multirow{2}{*}{\textbf{BLEU}} \\
      & 
      & \textbf{F1} & \textbf{BLEU} 
      & \textbf{F1} & \textbf{BLEU} 
      & \textbf{F1} & \textbf{BLEU} 
      & \textbf{F1} & \textbf{BLEU} 
      &  &  \\
      \midrule

      \multirow{7}{*}{\textbf{GPT-4o-mini}}
      & LoCoMo     & 25.02 & 19.75 & 18.41 & 14.77 & 12.04 & 11.16 & 40.36 & 29.05 & 3.75  & 3.50 \\
      & ReadAgent  &  9.15 &  6.48 & 12.60 &  8.87 &  5.31 &  5.12 &  9.67 &  7.66 & 6.25  & 6.25 \\
      & MemoryBank &  5.00 &  4.77 &  9.68 &  6.99 &  5.56 &  5.94 &  6.61 &  5.16 & 6.75  & 6.50 \\
      & MemGPT     & 26.65 & 17.72 & 25.52 & 19.44 &  9.15 &  7.44 & 41.04 & 34.34 & 3.25  & 3.50 \\
      & Zep        & 17.83 & 13.24 & 12.86 &  9.19 &  6.75 &  5.61 & 18.71 & 12.08 & 5.00  & 5.25 \\
      & A-Mem      & \underline{27.02} & \underline{20.09} & \underline{45.85} & \underline{36.67} & \underline{12.14} & \underline{12.00} & \underline{44.65} & \underline{37.06} & \underline{2.00} & \underline{2.00} \\
      & \textbf{Ours}
                   & \textbf{30.78} & \textbf{23.51} & \textbf{51.04} & \textbf{41.94} & \textbf{15.09} & \textbf{13.04} & \textbf{49.49} & \textbf{42.00} & \textbf{1.00} & \textbf{1.00} \\
      \midrule

      \multirow{7}{*}{\textbf{Qwen2.5-3B}}
      & LoCoMo     &  4.61 &  4.29 &  3.11 &  2.71 &  4.55 &  5.97 &  7.03 &  5.69 & 5.25  & 5.25 \\
      & ReadAgent  &  2.47 &  1.78 &  3.01 &  3.01 &  5.57 &  5.22 &  3.25 &  2.51 & 6.25  & 6.25 \\
      & MemoryBank &  3.60 &  3.39 &  1.72 &  1.97 &  6.63 &  6.58 &  4.11 &  3.52 & 6.00  & 6.00 \\
      & MemGPT     &  5.07 &  4.31 &  2.94 &  2.95 &  7.04 &  7.10 &  7.26 &  5.52 & 4.50  & 4.25 \\
      & Zep        & \underline{12.68} & \underline{9.44} & 12.74 & 8.11 & \underline{10.22} & 6.73 & \underline{19.43} & 11.38 & \underline{2.25} & 3.00 \\
      & A-Mem      & 12.57 & 9.01 & \textbf{27.59} & \textbf{25.07} & 7.12 & \underline{7.28} & 17.23 & \underline{13.12} & 2.50 & \underline{2.00} \\
      & \textbf{Ours}
                   & \textbf{16.17} & \textbf{10.33} & \underline{23.76} & \underline{21.44} & \textbf{11.85} & \textbf{10.03} & \textbf{25.91} & \textbf{20.15} & \textbf{1.25} & \textbf{1.25} \\
      \bottomrule
    \end{tabular}

\end{table*}

\section{Experiments}

\subsection{Experiment Setup}

\paragraph{Datasets and Evaluation Metrics.}

We evaluate Schema-Mem on \textbf{LoCoMo}~\cite{maharana-etal-2024-evaluating} and \textbf{LongMemEval}~\cite{wu2024longmemeval}. For LoCoMo, we evaluate 1,540 single-hop, multi-hop, temporal, and open-domain questions, excluding adversarial ones~\cite{kang-etal-2025-memory, Chhikara2025Mem0BP, Wang2025MIRIXMM, Du2025MemR3MR}. For LongMemEval, we test information extraction, multi-session reasoning, and knowledge updates on 100 randomly sampled five-session episodes~\cite{ke-etal-2025-flexibly}. More dataset details are provided in the supplementary material.

Following established protocols, we report F1 and BLEU-1 (BLEU) on both benchmarks, where F1 measures factual consistency and BLEU evaluates surface-level linguistic similarity between generated responses and ground truth. For LoCoMo, we also report Avg. Rank, which denotes the average rank of each model in the four types of questions, where a lower value indicates a better overall performance. Following previous work \cite{Fang2025LightMemLA}, for LongMemEval we additionally adopt an LLM-based accuracy metric, using GPT-4o to evaluate prediction correctness with the prompt from \cite{Fang2025LightMemLA}.

\begin{table}[t]
\centering
\caption{Main results on LongMemEval with different backbone models. Bold numbers indicate the best result within each backbone.}
\label{tab:longmemeval_results}
\small
\setlength{\tabcolsep}{6pt}
\renewcommand{\arraystretch}{1}
\begin{tabular}{llccc}
\toprule
\textbf{Model} & \textbf{Methods} & \textbf{F1} & \textbf{BLEU} & \textbf{Acc.} \\
\midrule
\multirow[c]{5}{*}{GPT-4o-mini}
& LoCoMo      & 16.44 & 12.41 & 0.16 \\
& MemoryBank  & 14.69 & 8.98  & 0.51 \\
& Zep         & 19.69 & 4.25  & 0.60 \\
& A-Mem       & 14.84 & 9.52  & 0.58 \\
& \textbf{Ours} & \textbf{20.94} & \textbf{13.17} & \textbf{0.66} \\
\midrule
\multirow[c]{5}{*}{Qwen2.5-3B}
& LoCoMo      & 11.50 & 8.25  & 0.14 \\
& MemoryBank  & 4.27  & 2.41  & 0.13 \\
& Zep         & 3.33 & 1.58  & 0.11 \\
& A-Mem       & 7.56  & 4.58  & 0.14 \\
& \textbf{Ours} & \textbf{13.96} & \textbf{10.16} & \textbf{0.16} \\
\bottomrule
\end{tabular}
\end{table}

\paragraph{Implementation Details.}

To evaluate the versatility and robustness of Schema-Mem across varying model scales and access paradigms, we adopt two different backbone LLMs. We select GPT-4o-mini \cite{openai_api_gpt4o_mini} as the representative for state-of-the-art proprietary models. For open-source experiments, we use Qwen2.5-3B \cite{Yang2024Qwen25TR} with local deployment via SGLang for efficient inference. In both the Schema Linking and Schema Update stages, the retrieval size parameter $k$ is set to 5. During the response generation stage, the retrieval size parameter $k$ is set to 15 for GPT-4o-mini and 10 for Qwen2.5-3B, respectively. The weighting factor $\alpha$ is set to 0.7. For text embedding, we use the all-MiniLM-L6-v2 model. All experiments are conducted on a Linux server with two NVIDIA 4090 GPUs. 

\paragraph{Baselines.}

To evaluate the effectiveness of our Schema-Mem, we compare it with a diverse set of state-of-the-art baselines: \textbf{LoCoMo} \cite{maharana-etal-2024-evaluating}, \textbf{ReadAgent} \cite{lee2024human}, \textbf{MemoryBank} \cite{zhong2024memorybank}, \textbf{MemGPT} \cite{packer2023memgpt}, \textbf{Zep} \cite{rasmussen2025zep} and \textbf{A-Mem} \cite{xu2025mem}. The detailed introduction of baselines can be found in the supplementary material.

\begin{table*}[t]
\centering
\caption{Ablation study on LoCoMo and LongMemEval.}
\label{tab:ablation}

\renewcommand{\arraystretch}{1}
\setlength{\tabcolsep}{5pt}

\begin{tabular}{l|ccccc|cc}
\toprule
\multirow{2}{*}{\textbf{Method}} 
& \multicolumn{5}{c|}{\textbf{LoCoMo (F1)}} 
& \multicolumn{2}{c}{\textbf{LongMemEval}} \\

\cmidrule(lr){2-6}\cmidrule(lr){7-8}

& \textbf{Multi Hop} 
& \textbf{Temporal} 
& \textbf{Open Domain} 
& \textbf{Single Hop} 
& \textbf{Total} 
& \textbf{F1} 
& \textbf{Acc.} \\

\midrule
\textbf{Schema-Mem}             & \textbf{30.78} & \textbf{51.04} & \textbf{15.09} & 49.49 & \textbf{44.24} & \textbf{20.94} & \textbf{0.66} \\
w/o schema                      & 26.55 & 48.57 & 12.09 & 46.10 & 40.91 & 16.48 & 0.40 \\
w/o schema extraction           & 28.03 & 50.42 & 13.92 & 47.65 & 42.53 & 17.39 & 0.48 \\
w/o schema linking              & 29.27 & 49.48 & 13.70 & \textbf{49.91} & 43.78 & 20.19 & 0.61 \\
w/o linking and update          & 30.36 & 50.89 & 12.24 & 48.21 & 43.26 & 20.07 & 0.54 \\
w/o link verification           & 28.74 & 47.81 & 12.06 & 49.00 & 42.73 & 20.17 & 0.60 \\

\bottomrule
\end{tabular}

\end{table*}

\begin{figure*}[t]
     \centering
     \begin{subfigure}[b]{0.19\textwidth}
         \centering
         \includegraphics[width=\textwidth]{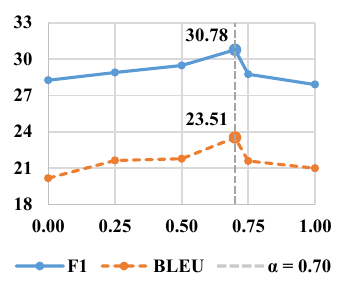}
         \caption{Multi Hop}
         \label{fig:multi}
     \end{subfigure}
     \begin{subfigure}[b]{0.19\textwidth}
         \centering
         \includegraphics[width=\textwidth]{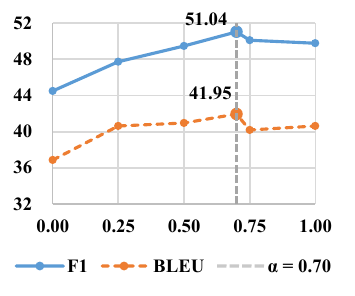}
         \caption{Temporal}
         \label{fig:temp}
     \end{subfigure}
     \begin{subfigure}[b]{0.19\textwidth}
         \centering
         \includegraphics[width=\textwidth]{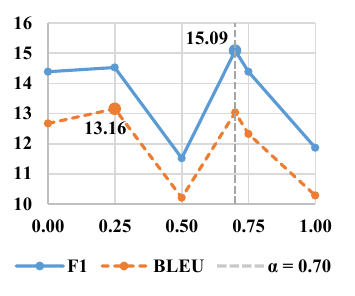}
         \caption{Open Domain}
         \label{fig:open}
     \end{subfigure}
     \begin{subfigure}[b]{0.19\textwidth}
         \centering
         \includegraphics[width=\textwidth]{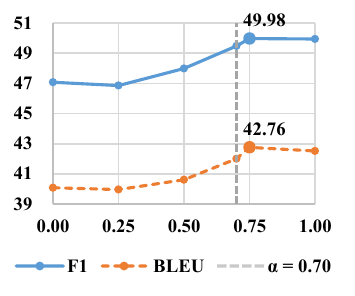}
         \caption{Single Hop}
         \label{fig:sing}
     \end{subfigure}
     \begin{subfigure}[b]{0.19\textwidth}
         \centering
         \includegraphics[width=\textwidth]{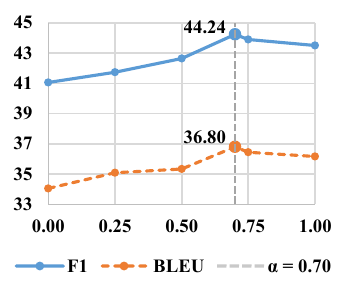}
         \caption{Average}
         \label{fig:avg}
     \end{subfigure}
     \caption{Impact of hybrid retrieval weight $\alpha$ across different task categories with GPT-4o-mini as the base model on LoCoMo benchmark. Bold labels mark the maximum value. \(\alpha=0.70\) is the default setting used in the main experiments.} 
     \label{fig:alpha}
\end{figure*}

\begin{figure}[ht]
    \centering
    \begin{subfigure}[b]{0.45\columnwidth}
        \centering
        \includegraphics[width=\linewidth]{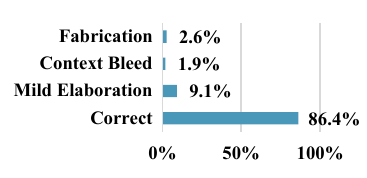}
        \caption{Faithfulness of schema extraction}
        \label{fig:raw_extraction_outcomes}
    \end{subfigure}
    \hfill
    \begin{subfigure}[b]{0.45\columnwidth}
        \centering
        \includegraphics[width=\linewidth]{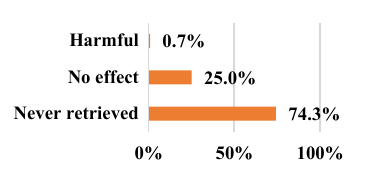}
        \caption{Propagation of extraction errors}
        \label{fig:unsupported_schema_effects}
    \end{subfigure}
    \caption{Faithfulness and propagation analysis of schema extraction. (a) Faithfulness outcomes for 1,000 sampled propositions evaluated against their source dialogues. (b) Propagation outcomes for 136 unsupported schemas traced through retrieval and downstream QA.}
    \label{fig:extraction_faithfulness_audit}
\end{figure}

\subsection{Experiment Results}

The experimental results on LoCoMo and LongMemEval demonstrate the effectiveness and robustness of our approach across diverse reasoning tasks and evaluation settings. As shown in Table~\ref{tab:locomo_results}, Schema-Mem consistently achieves the best results across all task categories under the GPT-4o-mini backbone, demonstrating its effectiveness in leveraging structured and evolving memory for long-context conversational reasoning. Under the smaller Qwen2.5-3B backbone, Schema-Mem still achieves the best average rank and performs strongly on multi-hop, open-domain, and single-hop questions. Compared with strong memory-based baselines such as A-Mem and Zep, our method demonstrates more consistent overall performance across task categories, including scenarios that require long-range dependency modeling and multi-step reasoning. Moreover, simultaneous improvements in F1 and BLEU indicate that the performance gains reflect improved generation quality rather than metric-specific optimization. On LongMemEval, Table~\ref{tab:longmemeval_results} shows that our approach outperforms all baselines across F1, BLEU, and accuracy metrics under different backbone models, demonstrating its effectiveness in retaining and utilizing long-term contextual information. 

\subsection{Ablation Study}

Table~\ref{tab:ablation} presents the ablation results on LoCoMo and LongMemEval to evaluate the effectiveness of schema units as well as the linking and updating mechanisms for long-term memory modeling. 

\paragraph{Impact of schema units.}
Removing schema extraction together with linking and updating (w/o schema) causes the largest performance drop, showing that schema units are essential for organizing long-term memories. In the w/o schema extraction setting, schema units are replaced with utterance summaries and keywords while retaining linking and update operations. Although this setting partially recovers performance compared with w/o schema, it still performs worse than the full model, indicating that schema units provide a more accurate and stable representation for memory construction and retrieval.

\paragraph{Effectiveness of linking and update.}
Removing schema linking (w/o schema linking) or disabling both linking and update (w/o linking \& update) reduces the overall performance on LoCoMo and LongMemEval, indicating that schema association and memory maintenance are beneficial at the aggregate level. Moreover, removing the LLM-based link verification process (w/o link verification), where new schema units are directly linked to retrieved candidates without semantic verification, leads to even larger performance degradation than removing schema linking, highlighting the necessity of LLM-guided semantic linking for constructing reliable memory structures.

\begin{figure*}[t]
    \centering
    \includegraphics[width=0.9\linewidth]{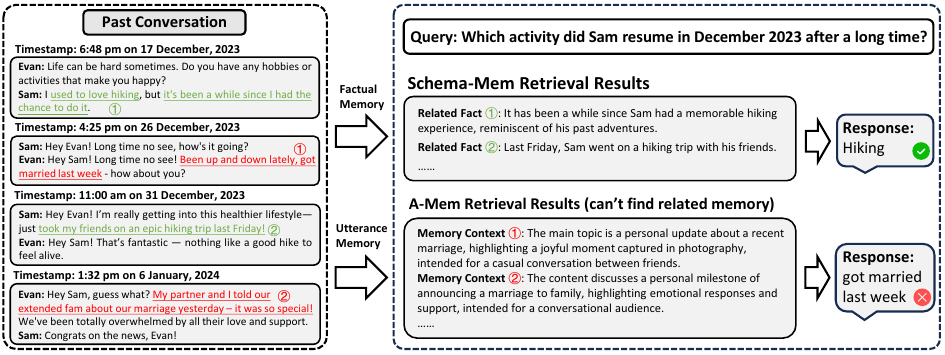}
    \caption{Case study of Schema-Mem.}
    \label{fig:case}
\end{figure*}

\subsection{Hybrid Retrieval Analysis}

We analyze the sensitivity of Schema-Mem to the hybrid retrieval weight \(\alpha\) on LoCoMo using GPT-4o-mini, where \(\alpha\) balances BM25-based lexical matching and embedding-based semantic similarity. As shown in Figure~\ref{fig:alpha}, increasing \(\alpha\) from 0 to 0.70 improves the overall F1 from 41.06 to 44.24 and also gives the highest average BLEU, indicating that semantic retrieval helps complement lexical matching. However, moving further toward embedding-only retrieval does not consistently improve performance, suggesting that exact lexical cues remain useful for identifying entities and cross-turn evidence. The best value varies slightly across task types, with Multi-hop and Temporal questions peaking around \(\alpha=0.70\), while Open-domain and Single-hop questions show a less uniform trend. Overall, among the tested weights in this setting, a moderately semantic-oriented weight (\(\alpha=0.70\)) provides the best balance.

\subsection{Faithfulness and Error Propagation Analysis}
To assess the reliability of schema extraction and the downstream impact of its errors, we sampled 1,000 propositions directly from the extraction log and evaluated each against its source dialogue using GPT-4o. As shown in Figure~\ref{fig:extraction_faithfulness_audit}(a), 86.4\% of the extracted propositions are supported by the source dialogue. Among the remaining cases, 9.1\% are mild over-generalizations or unsupported details that preserve the main topic, 1.9\% involve speaker or context mixing from nearby dialogue, and 2.6\% contain clearly unsupported factual content. We further traced the 136 unsupported schemas through retrieval and QA. Figure~\ref{fig:extraction_faithfulness_audit}(b) shows that 74.3\% were never retrieved and 25.0\% were retrieved without an identifiable downstream effect; only one schema (0.7\%) formed an identified harmful retrieval-to-answer chain. This trace-based audit suggests limited observed harmful propagation of extraction errors in the evaluated setting, while not constituting a causal guarantee.

\subsection{Efficiency Analysis}

To evaluate Schema-Mem's efficiency, we compare its computational cost with A-Mem on LoCoMo using GPT-4o-mini in both the Memorizing and Response phases. As shown in Table~\ref{tab:cost}, Schema-Mem incurs higher memorization cost than A-Mem, requiring more tokens (3061.30 vs. 1953.99), LLM calls (2.71 vs. 2.00), and runtime (22.48 s vs. 11.25 s) per utterance, mainly due to schema extraction, linking, and updating. This overhead can be moved away from the user-facing path through asynchronous or incremental memory construction. In the Response Phase, Schema-Mem substantially reduces inference cost, consuming fewer tokens (4584.85 vs. 10341.29) and less runtime (2.75 s vs. 3.18 s) per query. This suggests that structured schema units and explicit memory links help retrieve more compact and relevant evidence, reducing redundant context during response generation.

\begin{table}[t]
\centering
\caption{Comparison of token usage, LLM calls, and runtime in memorizing and response phases.}
\label{tab:cost}

\small
\setlength{\tabcolsep}{4pt}
\renewcommand{\arraystretch}{1.1}

\begin{tabular}{lcccc}
\toprule
\multirow{2}{*}{\textbf{Evaluation}}
& \multicolumn{2}{c}{\textbf{Memorizing}}
& \multicolumn{2}{c}{\textbf{Response}} \\

\cmidrule(lr){2-3}
\cmidrule(lr){4-5}

& \textbf{A-Mem} & \textbf{Ours}
& \textbf{A-Mem} & \textbf{Ours} \\

\midrule
Token     & 1953.99 & 3061.30 & 10341.29 & 4584.85 \\
LLM Calls & 2.00    & 2.71    & 2.00     & 2.00 \\
Time (s)  & 11.25   & 22.48   & 3.18     & 2.75 \\

\bottomrule
\end{tabular}
\end{table}

\subsection{Case Study}

As shown in Figure~\ref{fig:case}, we present a representative example where Schema-Mem successfully retrieves the correct evidence from long-term conversation history and produces the correct answer, while A-Mem fails due to irrelevant memory retrieval. Specifically, the query asks: \emph{``Which activity did Sam resume in December 2023 after a long time?''} Given this query, Schema-Mem retrieves factual-level factual memories that directly capture both the long-term inactivity and the recent resumption, such as \emph{``it has been a while since Sam had a memorable hiking experience''} and \emph{``Sam went on a hiking trip with his friends''}, which provide sufficient and consistent evidence for answering the question correctly (\emph{Hiking}). In contrast, A-Mem retrieves utterance-level memory contexts centered on an unrelated topic (Evan's marriage announcement and family reactions), which do not contain the queried activity and therefore mislead the model into producing an incorrect response (\emph{got married last week}). The contrast shows that structured schema units are more robust to topic drift and better ground answers in relevant evidence, while utterance-level memory introduces off-topic contexts that hurt retrieval and accuracy.

\section{Conclusion}
In this paper, we propose Schema-Mem, a structured and evolving memory framework that overcomes the limitations of existing conversational memory systems in fact-level storage and memory evolution. To effectively capture factual knowledge from conversations, Schema-Mem analyzes each utterance and extracts propositions that represent key facts. These fact-centric representations are stored as schema units, enabling compact and structured long-term memory. Moreover, newly generated schema units are linked with previously stored units and further integrated through knowledge consolidation, allowing the memory to be continuously refined and evolved as the conversation progresses. Extensive experiments on two challenging benchmark datasets demonstrate that Schema-Mem consistently achieves state-of-the-art performance compared to strong baseline methods.

\section*{Acknowledgments}
This research was partially supported by the National Natural Science Foundation of China (Grants No.62406303), the Fundamental Research Funds for the Central Universities (No. WK2152026007) and CCF-NetEase ThunderFire Innovation Research Funding (NO. CCF-Netease 202512).

\bibliography{aaai2027}

\ifdefined\withsupplement
\clearpage
\def\incombinedsupplement{1}
\ifdefined\incombinedsupplement
\let\startsupplementdocument\relax
\let\endsupplementdocument\relax
\else
\documentclass[letterpaper]{article}

\usepackage[submission]{aaai2027}

\usepackage[hyphens]{url}
\urlstyle{rm}
\def\UrlFont{\rm}
\usepackage{graphicx}
\usepackage{natbib}
\usepackage{caption}
\usepackage{booktabs}
\usepackage{multirow}
\usepackage{amsmath}
\usepackage{enumitem}
\usepackage{subcaption}

\frenchspacing
\pdfinfo{
/TemplateVersion (2027.1)
}

\setcounter{secnumdepth}{2}

\title{Supplementary Material}

\newcommand{\startsupplementdocument}{\begin{document}}
\newcommand{\endsupplementdocument}{\bibliography{aaai2027}\end{document}}
\fi

\startsupplementdocument

\appendix

\section{Datasets}
\label{appendix:dataset}
We conduct experiments on two established datasets for long-term conversational memory.
\begin{itemize}
    \item \textbf{LoCoMo:} LoCoMo is a dataset designed to evaluate very long-term conversational memory \cite{maharana-etal-2024-evaluating}. Each conversation in LoCoMo has approximately 600 dialogues with 26k tokens and 200 questions on average. Constructed through a human-machine pipeline grounded in specific personas and temporal event graphs, it ensures long-range consistency and causal logic. We utilize LoCoMo to assess Schema-Mem's performance across diverse reasoning tasks, including Single-Hop, Multi-Hop, Temporal Reasoning and Open-Domain Knowledge, testing the system's ability to retrieve distinct facts over extended interaction periods. Following previous work \cite{kang-etal-2025-memory, Chhikara2025Mem0BP, Wang2025MIRIXMM, Du2025MemR3MR}, we exclude the Adversarial task, which is used to test whether unanswerable questions can be identified.
    
    \item \textbf{LongMemEval:} LongMemEval is a benchmark specifically designed to test the dynamic capabilities of memory systems in sustained interactions \cite{wu2024longmemeval}. Unlike static benchmarks, it focuses on core long-term memory abilities such as Information Extraction, Multi-Session Reasoning, and notably, Knowledge Updates and Abstention. The benchmark's design involves ``needle-in-a-haystack'' retrieval across scalable chat histories, providing a robust testbed for our structured graph-based retrieval approach. Following previous work \cite{ke-etal-2025-flexibly}, we randomly sample 100 episodes from the dataset, where each episode is configured to contain five sessions.
\end{itemize}

\section{Baselines}
\label{appendix:baselines}
We compare Schema-Mem with six representative baselines, described as follows.
\begin{itemize}
    \item \textbf{LoCoMo} \cite{maharana-etal-2024-evaluating}: 
    This baseline adopts a direct question-answering paradigm without explicit memory mechanisms, which incorporates the context of the conversation and the questions in the prompt.
    
    \item \textbf{ReadAgent} \cite{lee2024human}: 
    ReadAgent processes long context documents using a three step framework that segments content, distills concise memory representations, and retrieves relevant information on demand.
    
    \item \textbf{MemoryBank} \cite{zhong2024memorybank}: 
    By simulating the Ebbinghaus Forgetting Curve, MemoryBank introduces dynamic updates based on time decay, but this scalar mechanism risks prematurely discarding low-frequency critical information.
    
    \item \textbf{MemGPT} \cite{packer2023memgpt}: 
    MemGPT manages a virtual context window through OS-like function calls to archival storage, prioritizing context management over the automated structural extraction required for deep semantic alignment.
    
    \item \textbf{Zep} \cite{rasmussen2025zep}: 
    Zep constructs a temporally aware knowledge graph from conversations, integrating episodic, semantic, and entity memories to support dynamic updates and time-sensitive retrieval.
    
    \item \textbf{A-Mem} \cite{xu2025mem}: 
    Organizing memory as interconnected notes inspired by Zettelkasten, A-Mem supports evolution but operates at a coarser node-level granularity.
\end{itemize}

\begin{figure*}[htbp]
     \centering
     \begin{subfigure}[b]{0.19\textwidth}
         \centering
         \includegraphics[width=\textwidth]{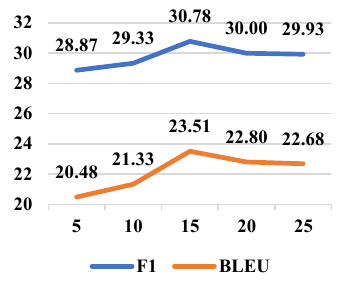}
         \caption{Multi Hop}
         \label{fig:retri_k_multi}
     \end{subfigure}
     \begin{subfigure}[b]{0.19\textwidth}
         \centering
         \includegraphics[width=\textwidth]{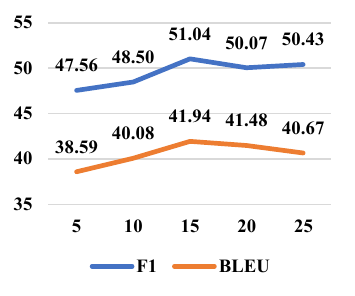}
         \caption{Temporal}
         \label{fig:retri_k_temp}
     \end{subfigure}
     \begin{subfigure}[b]{0.19\textwidth}
         \centering
         \includegraphics[width=\textwidth]{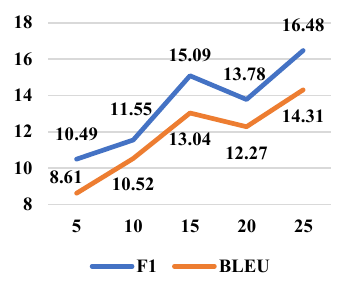}
         \caption{Open Domain}
         \label{fig:retri_k_open}
     \end{subfigure}
     \begin{subfigure}[b]{0.19\textwidth}
         \centering
         \includegraphics[width=\textwidth]{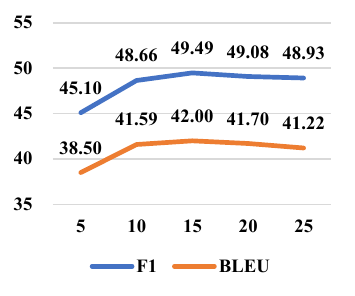}
         \caption{Single Hop}
         \label{fig:retri_k_sing}
     \end{subfigure}
     \begin{subfigure}[b]{0.19\textwidth}
         \centering
         \includegraphics[width=\textwidth]{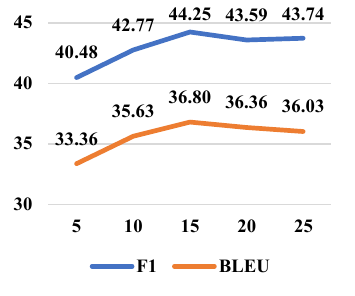}
         \caption{Average}
         \label{fig:retri_k_avg}
     \end{subfigure}
     \caption{Impact of memory retrieval parameter k across different task categories with GPT-4o-mini as the base model on LoCoMo benchmark.} 
     \label{fig:retri_k}
\end{figure*}

\section{More Effectiveness Analysis for Linking and Update}
\label{appendix:intermediate_analysis}

To further evaluate the effectiveness of the intermediate memory components, we analyze the two modules responsible for organizing and evolving schema units: \textbf{Schema Linking} and \textbf{Schema Update}. For Schema Linking, we compare the semantic similarity of linked schema pairs with that of randomly paired schemas and use GPT-4o to evaluate link correctness and relevance. For Schema Update, we measure semantic similarity before and after updating to assess semantic preservation, and use GPT-4o to judge whether the updates are appropriate and factually correct.

\paragraph{Schema Linking.} The Schema Linking module is responsible for identifying meaningful semantic connections between newly generated schema units and historical schema units. Table~\ref{tab:linking_results} presents the evaluation results.

\begin{table}[h]
\centering
\caption{Linking stage evaluation results.}
\label{tab:linking_results}
\begin{tabular}{lc}
\hline
\textbf{Metric} & \textbf{Value} \\
\hline
Linked similarity & 0.71 \\
Random baseline & 0.16 \\
Link Correctness & 0.94 \\
Relevance (1--5) & 4.22 \\
\hline
\end{tabular}
\end{table}

Linked similarity measures semantic similarity between linked schema pairs, while the random baseline provides a reference score computed from randomly paired schemas. Link Correctness and Relevance are evaluated by the LLM evaluator, measuring the fraction of correct links and the semantic relatedness of linked pairs, respectively. The substantial gap between linked similarity and the random baseline demonstrates that the linking stage reliably captures meaningful semantic relationships. Moreover, the high Link Correctness score and Relevance score further show that the most generated links are factually appropriate and semantically relevant.


\paragraph{Schema Update.} The Schema Update module integrates newly acquired information into existing schema units while attempting to preserve previously encoded semantics. Table~\ref{tab:updating_results} presents the evaluation results.

\begin{table}[h]
\centering
\caption{Updating stage evaluation results.}
\label{tab:updating_results}
\begin{tabular}{lc}
\hline
\textbf{Metric} & \textbf{Value} \\
\hline
Semantic drift & 0.72 \\
Update Correctness & 0.75 \\
\hline
\end{tabular}
\end{table}

Semantic drift measures the similarity between schemas before and after the update process, where higher values indicate better preservation of original semantics. Update Correctness measures the proportion of schema updates judged by the LLM evaluator as appropriate and factually correct. The results suggest that the updating mechanism maintains strong semantic consistency while still enabling effective integration of new information into the schema representation.

\section{Retrieval Size Parameter Analysis}

We analyze the sensitivity of Schema-Mem to the retrieval size parameter $k$ on LoCoMo using GPT-4o-mini, reporting results for Multi-hop, Temporal, Open-domain, Single-hop, and the overall average. As shown in Figure~\ref{fig:retri_k}, increasing $k$ from 5 to 15 consistently improves both F1 and BLEU, indicating better evidence coverage, whereas further increasing $k$ to 20 or 25 yields diminishing returns or slight degradation due to redundant and noisy candidates. The drop is more evident in BLEU, suggesting a trade-off between recall and generation precision. Notably, Open-domain tasks continue to benefit from larger $k$, likely because relevant evidence is sparser and harder to retrieve. Overall, a moderate retrieval size (e.g., $k \approx 15$) offers the best balance in most settings.

\section{Analysis of LongMemEval Sampling Variance}
\label{appendix:longmemeval_variance}


Since the original LongMemEval benchmark is relatively large-scale and computationally expensive to evaluate repeatedly, we conduct experiments on a sampled subset of the dataset. To assess robustness, we repeat the evaluation with three different random seeds and report the mean and standard deviation in Table~\ref{tab:longmemeval_variance}.

\begin{table}[h]
\centering
\caption{Performance comparison on LongMemEval over three random seeds (mean $\pm$ standard deviation).}
\label{tab:longmemeval_variance}
\begin{tabular}{lcc}
\hline
\textbf{Metric} & \textbf{Ours} & \textbf{A-mem} \\
\hline
F1 & $21.25 \pm 1.63$ & $14.30 \pm 0.38$ \\
BLEU & $13.67 \pm 1.20$ & $8.84 \pm 0.49$ \\
Accuracy & $0.65 \pm 0.04$ & $0.57 \pm 0.02$ \\
\hline
\end{tabular}
\end{table}

The relatively small standard deviations across different runs demonstrate the statistical stability and robustness of our method. Moreover, our approach consistently outperforms the A-mem baseline across all evaluation metrics.

\begin{table}[htbp]
\centering
\caption{Results on LoCoMo with the Qwen3.5-9B backbone. Best results are highlighted in \textbf{bold}.}
\label{tab:qwen35_results}
\small
\setlength{\tabcolsep}{1pt}
\renewcommand{\arraystretch}{1}
\begin{tabular}{lcc|cc|cc|cc}
\toprule
\multirow{2}{*}{\textbf{Method}}
& \multicolumn{2}{c|}{\textbf{Multi-hop}}
& \multicolumn{2}{c|}{\textbf{Temporal}}
& \multicolumn{2}{c|}{\textbf{Open-domain}}
& \multicolumn{2}{c}{\textbf{Single-hop}} \\
\cmidrule(lr){2-9}
& \textbf{F1} & \textbf{BLEU}
& \textbf{F1} & \textbf{BLEU}
& \textbf{F1} & \textbf{BLEU}
& \textbf{F1} & \textbf{BLEU} \\
\midrule
A-Mem & 23.29 & 15.64 & 31.99 & 27.44 & 15.11 & 13.29 & 35.69 & 30.80 \\
\textbf{Ours} & \textbf{25.75} & \textbf{17.44} & \textbf{41.28} & \textbf{36.43} & \textbf{18.39} & \textbf{15.71} & \textbf{49.87} & \textbf{43.65} \\
\bottomrule
\end{tabular}
\end{table}

\begin{table}[htbp]
\centering
\caption{Comparison of Schema-Mem's computational cost on the full LoCoMo benchmark across GPT-4o-mini and Qwen2.5-3B.}
\label{tab:backbone_cost}
\small
\setlength{\tabcolsep}{6pt}
\renewcommand{\arraystretch}{1.1}
\begin{tabular}{lccc}
\toprule
\textbf{Backbone} & \textbf{Tokens} & \textbf{LLM Calls} & \textbf{Time (s)} \\
\midrule
\multicolumn{4}{l}{\textit{Memorizing (per utterance)}} \\
GPT-4o-mini & 3061.30 & 2.71 & 22.48 \\
Qwen2.5-3B  & 2376.71  & 2.40 & 9.52  \\
\midrule
\multicolumn{4}{l}{\textit{Response (per query)}} \\
GPT-4o-mini & 4584.85 & 2.00 & 2.75  \\
Qwen2.5-3B  & 2410.28  & 2.03 & 1.77  \\
\bottomrule
\end{tabular}
\end{table}

\section{Effect of Backbone Capacity on Temporal Reasoning}
\label{appendix:backbone_capacity}

To examine whether the temporal shortfall observed with Qwen2.5-3B reflects a limitation of the smaller backbone rather than an inherent limitation of Schema-Mem, we additionally evaluate Schema-Mem and A-Mem using the stronger Qwen3.5-9B backbone on LoCoMo. As shown in Table~\ref{tab:qwen35_results}, Schema-Mem outperforms A-Mem across all question types. This reversal relative to the Qwen2.5-3B temporal results is consistent with the smaller backbone having limited capacity to fully leverage the structured evidence required for temporal reasoning. 

\begin{table*}[t]
\centering
\caption{Ablation on Schema Update on LoCoMo and LongMemEval (GPT-4o-mini). The \textit{w/o schema update} variant disables Schema Update while retaining Schema Linking and link verification under the same configuration as the full model. Best results are highlighted in \textbf{bold}.}
\label{tab:schema_update_ablation}

\renewcommand{\arraystretch}{1}
\setlength{\tabcolsep}{5pt}

\begin{tabular}{l|ccccc|cc}
\toprule
\multirow{2}{*}{\textbf{Method}} 
& \multicolumn{5}{c|}{\textbf{LoCoMo (F1)}} 
& \multicolumn{2}{c}{\textbf{LongMemEval}} \\

\cmidrule(lr){2-6}\cmidrule(lr){7-8}

& \textbf{Multi Hop} 
& \textbf{Temporal} 
& \textbf{Open Domain} 
& \textbf{Single Hop} 
& \textbf{Total} 
& \textbf{F1} 
& \textbf{Acc.} \\

\midrule
\textbf{Schema-Mem}             & \textbf{30.78} & \textbf{51.04} & \textbf{15.09} & 49.49 & \textbf{44.24} & \textbf{20.94} & \textbf{0.66} \\
w/o schema update               & 28.06 & 49.15 & 12.86 & \textbf{50.02} & 43.50 & 19.74 & 0.59 \\

\bottomrule
\end{tabular}

\end{table*}

\section{Computational Cost Analysis Across Backbones}
\label{appendix:backbone_cost}

To evaluate how the computational overhead of Schema-Mem varies across proprietary and open-source backbones, we compare its token usage, LLM calls, and runtime on the full LoCoMo benchmark using GPT-4o-mini and locally deployed Qwen2.5-3B (served via SGLang), as summarized in Table~\ref{tab:backbone_cost}. In the Memorizing phase, Qwen2.5-3B incurs lower overhead than GPT-4o-mini across all metrics, averaging 2,376.7 tokens, 2.40 LLM calls, and 9.52\,s per utterance compared with 3,061.30 tokens, 2.71 calls, and 22.48\,s for GPT-4o-mini, while avoiding API fees through local deployment. In the Response phase, Qwen2.5-3B uses a comparable number of LLM calls per query (2.03 vs.\ 2.00) while reducing token consumption (2,410.3 vs.\ 4,584.85) and latency (1.77\,s vs.\ 2.75\,s), which is partly attributable to its smaller answer-time retrieval depth ($k=10$ vs.\ $k=15$) and lower local inference latency. Overall, these results show that Schema-Mem remains practical and computationally affordable when deployed with a lightweight open-source backbone.

\section{Additional Ablation on Schema Update}
\label{appendix:schema_update_ablation}

To complement the ablation study in the main paper and examine the effect of Schema Update when Schema Linking is retained, we evaluate a variant without Schema Update (\textit{w/o schema update}) under the same GPT-4o-mini configuration as the full model. As shown in Table~\ref{tab:schema_update_ablation}, disabling Schema Update degrades overall performance on both benchmarks. On LoCoMo, overall F1 drops by 0.74 points from 44.24 to 43.50, driven by clear reductions on Multi-hop (30.78 to 28.06), Open-domain (15.09 to 12.86), and Temporal (51.04 to 49.15), while Single-hop is slightly higher without updating (50.02 vs.\ 49.49). On LongMemEval, removing Schema Update lowers F1 from 20.94 to 19.74 and accuracy from 0.66 to 0.59. Together, these results confirm that Schema Update provides meaningful gains for knowledge updates and cross-turn reasoning.

\begin{table}[t]
\centering
\caption{F1 scores on LoCoMo (GPT-4o-mini) for A-Mem across evolution neighbor counts ($k$) and Schema-Mem.}
\label{tab:compute_attribution}
\small
\setlength{\tabcolsep}{3.5pt}
\renewcommand{\arraystretch}{1}
\begin{tabular}{lcccc}
\toprule
\multirow{3}{*}{\textbf{Category}}
& \multicolumn{3}{c}{\textbf{A-Mem}}
& \multirow{3}{*}{\textbf{Schema-Mem}} \\
\cmidrule(lr){2-4}
& \textbf{Paper} & \multicolumn{2}{c}{\textbf{Reproduced}} & \\
\cmidrule(lr){2-2}\cmidrule(lr){3-4}
& $k=5$ & $k=5$ & $k=12$ & \\
\midrule
Multi-hop   & 27.02 & 27.14 & 26.34 & \textbf{30.78} \\
Temporal    & 45.85 & 38.97 & 36.55 & \textbf{51.04} \\
Open-domain & 12.14 & 11.16 & 11.16 & \textbf{15.09} \\
Single-hop  & 44.65 & 41.08 & 40.19 & \textbf{49.49} \\
\midrule
\textbf{Total} & 39.65 & 36.22 & 35.08 & \textbf{44.24} \\
\bottomrule
\end{tabular}
\end{table}

\section{Effect of Memory Construction Token Budget}
\label{appendix:compute_attribution}

To examine whether Schema-Mem's gains stem from its higher memory construction token usage of 3,061.30 versus 1,953.99 tokens per utterance for A-Mem on LoCoMo with GPT-4o-mini, we reproduce A-Mem at its default evolution neighbor count of $k=5$ and increase it to $k=12$, raising its construction cost to 3,095 tokens per utterance while keeping LLM calls and answer-time retrieval depth fixed. As shown in Table~\ref{tab:compute_attribution}, matching construction tokens degrades A-Mem, reducing overall F1 by 1.14 points from 36.22 to 35.08 relative to the reproduced $k=5$ baseline, with declines across three categories and no change on Open-domain. By contrast, Schema-Mem reaches 44.24 overall F1 and outperforms A-Mem across all four categories under a comparable construction token budget, highlighting that its advantage stems from structured fact-level schema representation and memory evolution rather than extra construction token consumption.

\section{Prompt Templates}
In this section, we present the prompts used in Schema-Mem. Their design was informed by the prompt templates introduced in A-Mem \cite{xu2025mem}, with adaptations for the structured schema operations in our framework. The prompts for Schema Extraction, Schema Linking, and Schema Update are shown in Table~\ref{tab:prompt1} and Table~\ref{tab:prompt2}.

\begin{table*}[htbp]
\centering
\begin{tabular}{@{}p{\textwidth}@{}}
\toprule
\textbf{Utterance Analysis}\\
Generate a structured analysis of the following content by:

1. Identifying and extracting keywords, including nouns, noun phrases, and phrases containing numerical values or time information.\\
2. Generating a context summary that synthesizes the "Prior Context" with the current "Content for Analysis"\\
3. Creating relevant categorical tags.\\

Format the response as a JSON object:\\
\{\\
\quad"keywords": [\\
\qquad// Extract all nouns, noun phrases, and phrases containing numbers (e.g., "50\%", "3 items") or time (e.g., "10 AM", "last year").\\
\qquad// Extract ONLY from "Content for Analysis"\\
\quad],\\
\quad"context": \\
\qquad// one sentence summarizing that clearly states what the speaker means in the Content for Analysis\\
\quad"tags": [\\
\qquad// several broad categories/themes for classification\\
\qquad// Include domain, format, and type tags\\
\qquad// At least three tags, but don't be too redundant.\\
\quad]\\
\}\\
\midrule
\textbf{Proposition Extraction}\\

You are an expert Information Extraction system.\\
        
**Task:**\\
Analyze the [Dialogue] and the provided [Entity List].\\
Break down the information involving these entities into distinct Propositions (factual statements). \\
Use the optional [Context] section to better interpret the meaning or reference of the current dialogue.\\

**Constraints:**\\
1. **Coverage**: Try to ensure every entity in the [Entity List] appears in at least one proposition, provided there is factual context in the dialogue.\\
2. **Grouping**: For each proposition, list strictly the entities from the [Entity List] that participate in that specific fact.\\
3. **Independence**: Each proposition should describe a single event, relationship, or attribute.\\
4. **Context Use**: If the [Dialogue] contains references (e.g., pronouns or ellipsis) or implicit facts that can only be resolved using [Context], use that context to interpret and generate accurate propositions.\\
5. **Context Preference**: In case of ambiguity in the [Dialogue], prefer interpretations that are coherent with the [Context], if provided.\\
6. **Entity Explanation**: If any entity (or its referents, such as pronouns or descriptive phrases) appears multiple times across the [Context] and [Dialogue], generate a separate explanatory proposition for such entity that explains its meaning, role, or relevance based on information from both sources.\\

[Context]:\\
\{context\}\\

[Dialogue]:\\
\{dialogue\}\\

[Entity List]:\\
\{keywords\}\\

\bottomrule
\end{tabular}
\caption{Prompts of Schema Extraction.}
\label{tab:prompt1}
\end{table*}

\begin{table*}[htbp]
\centering
\begin{tabular}{@{}p{\textwidth}@{}}
\toprule

You are an AI memory evolution agent responsible for managing and evolving a knowledge base.\\
Analyze MULTIPLE new memory according to content and keywords, also with their several nearest neighbors memory.\\
Make batch decisions about their evolution.\\

For each new memory, determine:\\
1. Should this memory be evolved? Consider its relationships with other memories.\\
2. What specific actions should be taken (strengthen, update\_neighbor)?\\
    2.1 If choose to strengthen the connection, you must explicitly specify the neighbor memory IDs that are related to the new memory, and modify the new memory's content and keywords based on the content of those related neighbor memories.\\
    2.2 If choose to update\_neighbor, you can update the content and keywords of these memories based on the understanding of these memories. If the content and keywords are not updated, the new content and keywords be the same as the original ones. Generate the new content and keywords in the sequential order of the input neighbors.\\
Keywords should be determined by the content of these characteristic of these memories, which can be used to retrieve them later and categorize them.\\
Note that the length of new\_content\_neighborhood must exactly equal the number of input **The nearest neighbors memories**, and the length of new\_keywords\_neighborhood must must exactly equal the number of input **The nearest neighbors memories**. Each element in new\_content\_neighborhood and new\_keywords\_neighborhood must correspond one-to-one and in order with The nearest neighbors memories.\\
\\
=== NEW MEMORIES TO PROCESS ===\\
\{batch\_memories\}

Return your decisions as a JSON object with the following structure:\\
\{\{\\
\hspace{0.4cm}"decisions": [\\
\hspace{0.8cm}\{\{\\
\hspace{1.2cm}"memory\_index": 0,\\
\hspace{1.2cm}"should\_evolve": true/false,\\
\hspace{1.2cm}"actions": ["strengthen", "update\_neighbor"],\\
\hspace{1.2cm}"suggested\_connections": ["neighbor\_memory\_ids\_1",...,"neighbor\_memory\_ids\_n"],\\
\hspace{1.2cm}"content\_to\_update": "new\_content",\\
\hspace{1.2cm}"keywords\_to\_update": ["keyword\_1",..."keyword\_n"],\\
\hspace{1.2cm}"new\_content\_neighborhood": ["new\_content",...,"new\_content"],\\
\hspace{1.2cm}"new\_keywords\_neighborhood": [["keyword\_1",...,"keyword\_n"],...["keyword\_1",...,"keyword\_n"]],\\
\hspace{0.8cm}\}\},\\
 \hspace{0.8cm}...\\
\hspace{0.4cm}]\\
\}\}

IMPORTANT: Process ALL \{num\_memories\} memories and return exactly \{num\_memories\} decisions.\\
\bottomrule
\end{tabular}
\caption{Prompts of Schema Linking and Schema Updating.}
\label{tab:prompt2}
\end{table*}

\endsupplementdocument

\fi
\end{document}